\documentclass[11pt,a4paper]{article}
\usepackage{aes}
\title[Language and Agent Reasoning]{\texorpdfstring{Does an Agent Reason in Language?\\Lessons from Adult Lesions for Evaluation}{Does an Agent Reason in Language? Lessons from Adult Lesions for Evaluation}}
\aesauthor[affil={1}]{Abhinav Madahar}
\aesauthor[affil={2}]{Emanuele La Malfa}
\aesaffiliation{1}{Independent Computer Scientist}
\aesaffiliation{2}{University of Oxford}
\aesemails{\aesemail{abhinav@abhinavmadahar.com}}
\begin{document}
\maketitle
\begin{abstract}
An agent's natural-language interface does not establish that natural language is the working medium of computation within its neural-network layers. Building on our lesion-theoretic and multilingual concept papers, we consider what adult aphasia patients demonstrated: specific mature cognitive capacities can survive severe linguistic impairment, particularly of grammar. Paediatric cases are outside our scope, leaving open whether language was necessary for acquiring those capacities. The adult cases do not establish a neural model's internal mechanism. We take no position on whether other research establishes that particular agents do not reason in language. Our argument is scoped to these adult cases and their implications: evaluation methodologies need not assume that reasoning within the model's layers takes place in natural language.
\end{abstract}

\section{Language as interface and working medium}
Does a neural language model reason through natural-language representations, or use language to communicate computations supported by other representations? The distinction concerns the medium of an operation, rather than the language in which a question or answer is expressed. A system can receive a verbal description of a problem and return a verbal answer without those observations determining the form of the intervening computation.

The language--thought distinction already informs LLM analysis \citep{mahowald2024}. We develop its neurological motivation and inferential limits, building on our concept papers on lesion-theoretic reasoning and multilingual representations \citep{madahar2025lesion,madahar2025thought}. This submission is scoped to what the cited adults with aphasia demonstrated and what follows from those observations. It offers a conceptual argument grounded in prior clinical studies. It reports no new patient study or model experiment and does not assess the wider evidence about agents' internal reasoning.

Our question concerns the underlying neural model, including when that model forms part of a software agent with tools and a controller. Within a transformer, hidden states are numerical representations. Their numerical form alone does not settle whether they encode natural-language structures or other representations supporting a task. Likewise, generated text can serve as an external working medium without establishing that every computation inside the layers proceeds in language.

\section{What adult lesions establish}
Aphasia is an acquired impairment of language. Broca's area, in left inferior frontal cortex, is historically associated with speech production and grammatical processing; Wernicke's area, around posterior temporal cortex, with comprehension. These are landmarks within distributed networks, not isolated syntax and meaning modules \citep{chang2015}. The clinical question is whether severe language impairment necessarily eliminates other cognitive capacities.

\citet{varley2005} studied three adults with extensive left-hemisphere lesions and severe agrammatism. Despite major grammatical deficits, they retained substantial arithmetic, including sensitivity to operand order and bracket structure. Tasks used Arabic numerals and paper and pencil; performance was not uniformly perfect, and lexical comprehension remained. An earlier report on S.A., one of these adults, found preserved simple causal reasoning and belief understanding \citep{varley2000}. Both are prior clinical studies.

The cases provide an existence proof of a restricted dissociation: some mature cognitive operations can survive profound impairment of natural-language grammar. The arithmetic evidence is particularly relevant because sensitivity to structured expressions persists despite severe difficulties with sentence grammar. A capacity for structured computation therefore need not stand or fall with intact natural-language grammar. This does not demonstrate complete absence of language, preservation of all reasoning, or absence of structured symbolic representations. The conclusion concerns the particular preserved capacities and the linguistic functions impaired in these adults.

\section{The inferential boundary}
This analysis considers adults whose injuries occurred after substantial cognitive and linguistic development; paediatric cases are outside its scope. Losing a capacity after development differs from never acquiring it. Language could have scaffolded learning of a subsequently preserved operation, even if that operation can later be exercised without intact grammar. The adult evidence therefore leaves developmental necessity unresolved: it cannot establish that the same capacities could have been acquired without language.

Residual language, compensation, and post-injury reorganization further constrain interpretation. Retained performance does not uniquely identify the surviving mechanism or show that it is identical to the mechanism used before injury. These qualifications limit the existence argument without erasing the observed dissociation between severe linguistic impairment and particular mature cognitive abilities.

For neural models, the acquisition/use distinction also separates two questions: what role linguistic training plays in acquiring a capacity, and what representations support exercising it after training. The clinical evidence does not answer either question for a transformer. It establishes no anatomical correspondence between human language networks and model components, and no language-independent mechanism in any particular model.

\section{Implication for agent evaluation}
The neurological argument weakens a general presupposition: using natural language to communicate need not mean using natural language as the working medium of every cognitive operation. Its relevance to agents is a boundary on what can be inferred from a linguistic interface. The presence of linguistic inputs, outputs, or intermediate text does not by itself establish that reasoning inside the layers is conducted in natural language.

The working medium of a particular agent remains undetermined by these adult aphasia cases. We do not argue that other research fails to establish that an agent does not reason in language; assessing that literature is outside this submission's scope. The methodological caution motivated by these adult cases is limited to the assumption itself: evaluation methodologies need not assume that an agent reasons in natural language within its neural-network layers.

\clearpage
\bibliography{references}
\end{document}